\documentclass[sigconf,nonacm]{aamas}

\usepackage{balance}

\makeatletter
\gdef\@copyrightpermission{
  \begin{minipage}{0.2\columnwidth}
   \href{https://creativecommons.org/licenses/by/4.0/}{\includegraphics[width=0.90\textwidth]{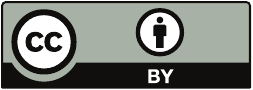}}
  \end{minipage}\hfill
  \begin{minipage}{0.8\columnwidth}
    \href{https://creativecommons.org/licenses/by/4.0/}{This work is licensed under a Creative Commons Attribution International 4.0 License.}
  \end{minipage}
  \vspace{5pt}
}
\makeatother

\setcopyright{none} 
\acmConference[]{}{}{}{}
\copyrightyear{2026}
\acmYear{2026}
\acmDOI{}
\acmISBN{}

\acmSubmissionID{}

\submissionType{}

\makeatletter
\AtBeginDocument{%
  \fancyhead[RE,RO]{\@headfootfont Preprint}
  \fancyfoot[RO,LE]{\footnotesize\thepage}
  \fancyfoot[L,C,R]{}%
  \fancypagestyle{firstpagestyle}{%
    \fancyhead[L,C,R]{}
    \fancyfoot[L,C,R]{}
    \fancyhead[RE,RO]{\@headfootfont Preprint}}}
\makeatother

\graphicspath{{./}}

\title[When Not to Exploit]{When Not to Exploit: LLM Poker Agents with Hierarchical Opponent Memory and Confidence Gates}

\author{\bfseries Kang Wang, Hongming Zhang, Yanna Wang, Bo Xu}

\affiliation{
  \institution{Institute of Automation, Chinese Academy of Sciences}
  \city{Beijing}
  \country{China}}

\email{wangkang2023@ia.ac.cn}

\newcommand{\bbh}{bb/100}
\newcommand{\sys}{\textsc{MemPlayer}}
\newcommand{\gtohero}{\textsc{GTO-Mem}}
\newcommand{\bayeshero}{\textsc{BayesExploit}}
\newcommand{\camohero}{\textsc{Camo}}
\newcommand{\imgcamo}{\textsc{ImageCamo}}

\begin{abstract}
In poker, profit against non-balanced opponents comes from modeling the
specific opponent instead of playing well in isolation. Large language
models (LLMs) are natural candidates for such adaptation, but their
opponent-modeling ability has not been measured systematically. We
build a four-rung ladder of LLM poker agents (memory, memory plus a
game-theory solver prior, exploitation gated by the LLM's own reads of
the opponent, and deception against opponents that model the agent
back), evaluated under a paired-deal protocol with all-in equity
correction, against opponents spanning exploitable styles, an
approximate solver, and adaptive LLMs. Three findings emerge. First,
memory converts exploitable styles into significant profit, and an
ablation attributes roughly half of that profit to the memory content
itself rather than prompt scaffolding; against adaptive opponents, it
adds nothing. Second, the LLM's reads of the opponent's current hand are
trustworthy but its
judgment of \emph{when to exploit} is biased: the gated agent wins
where opponents are exploitable, loses against balanced ones, and
collapses at six-max tables, where single-opponent reads do not survive
multiway pots. Third, an opponent's model of the agent is cheaply
writable: randomizing bet sizes corrupts it at no measurable cost, and
seeding a false persona before switching styles rewrites even a strong
exploiter's profile, at a seeding cost that 200 hands do not repay.
Across a thousand paired hands the strongest rung, solver prior plus
memory, earns about $780$ \bbh{} over the memory-only baseline, and at
a six-max table roughly sixty percent of the memory agent's profit
traces to the single most exploitable opponent. Profit comes from
opponents' leaks; for LLM agent design, opponent modeling is real but
bounded: effective heads-up, fragile in multiway pots and against
adaptive opponents.
\end{abstract}

\keywords{opponent modeling, LLM agents, no-limit Texas Hold'em, calibration, deception}

\begin{document}

\settopmatter{printacmref=false}

\maketitle

\section{Introduction}
In poker (throughout this paper, standard no-limit Texas Hold'em), the
recent history of AI is a history of solvers
\citep{campbell2002deepblue,silver2016alphago,zhang2020alphazero}: DeepStack
\citep{moravcik2017deepstack}, Libratus \citep{brown2018superhuman}, and
Pluribus \citep{brown2019superhuman} each defeated top human professionals
by approximating a Nash equilibrium. This objective is deliberately
opponent-free: an equilibrium strategy cannot be exploited in expectation
and, by the same construction, does not aim to exploit. Against a flawed
opponent it collects the equilibrium guarantee, not the larger profit
that targeting that opponent's specific leaks would yield. Superhuman
poker was therefore achieved without the skill that human professionals
regard as the marginal source of profit: \emph{opponent modeling},
identifying how a specific player deviates from equilibrium and tailoring
one's own strategy to harvest those deviations.

Human professionals profit exactly this way, with a mixture of recollection
(``this player three-bets light''), statistics (VPIP/PFR/AF), and reads of
opponents' current hands. LLM agents are natural candidates for this
toolkit: maintaining natural-language memory over long horizons
\citep{park2023generative,packer2023memgpt,lewis2020rag,wang2026hymem} and reasoning
probabilistically over narratives \citep{wei2022cot,kadavath2022know} are
what they are built for. Yet
existing LLM poker work, largely confined to heads-up or simplified variants
\citep{gupta2023poker,huang2024pokergpt,zhang2024agentpro,zhuang2025pokerbench},
evaluates static play quality, not \emph{per-opponent adaptation over time};
the opponent-modeling ability of LLMs has not been measured systematically.

Why has per-opponent adaptation remained out of reach for LLM agents? In our
preliminary experiments across several LLMs (documented in Appendix~E of
the supplementary material), three failure modes recur.
\emph{Heuristic reasoning}: models act on superficial rules (``the hand
looks good'') rather than equity, range, or pot-odds computation.
\emph{Factual misestimation}: models misjudge basic game facts (hand
strength, pot odds, opponent ranges), and the errors propagate into biased
reasoning and suboptimal actions. \emph{Knowing--doing gap}: a model whose
reasoning correctly concludes ``fold'' may still emit ``raise.'' Each
failure strikes a capability exploitation depends on---estimating the
opponent's range and holding, computing whether a deviation has positive
expected value, executing the chosen action---so an LLM agent can play
passable baseline poker while remaining unable to harvest any particular
opponent's leaks.

What, then, does an LLM agent need in order to exploit? The three
capabilities above are generic. Exploitation itself is per-opponent, and
harvesting a
particular opponent's leaks requires accumulated knowledge of \emph{that}
opponent: which hands they enter, how they size their bets, how they respond
to pressure. The professional's toolkit (recollection, statistics, a settled
sense of style) is exactly this knowledge, held as memory. We operationalize
it as a three-level hierarchical opponent memory. This paper treats opponent
modeling as the object of study (what it buys, where it fails, and what it
costs the agent that uses it) and asks three questions:

\begin{enumerate}
\item \textbf{Does hierarchical memory help?} Can an LLM agent that maintains
short-term profiles, long-term iterative summaries, and exponentially weighted
moving-average (EWMA) statistics of each opponent convert memory into profit,
relative to the same LLM without memory?
\item \textbf{Where does model-based exploitation break?} When the agent also
reads the opponent's \emph{current hand} through a posterior and mixes a solver
policy with an exploitative one under a confidence gate, which components
calibrate well, which fail, and what does that cost?
\item \textbf{What does exploitation cost the exploiter?} Opponents that model
the agent back (other LLM agents, mirror agents with the same memory system)
make the agent's own betting patterns legible. Does a light camouflage layer
pay for itself, and can deliberate image seeding (paying upfront to plant a
false persona in the opponent's memory) tilt the reads of the exploiter
itself?
\end{enumerate}

To answer these questions, we build a four-rung ladder of LLM poker agents
that isolates each source of advantage: pure hierarchical memory ($\sys$)
$\rightarrow$ solver prior plus memory ($\gtohero$) $\rightarrow$ posterior
reading plus confidence-gated exploitation ($\bayeshero$) $\rightarrow$
deception against reverse modeling ($\camohero$ + $\imgcamo$). Each rung is
evaluated against a five-opponent heads-up panel spanning exploitable styles,
a GTO baseline, and two adaptive LLM opponents. All experiments use a paired
evaluation protocol (shared deal sequences across arms, all-in equity
correction, and moving-block bootstrap confidence intervals) that measures
opponent-modeling skill rather than card luck.

\textbf{Our main contributions are as follows:}
\begin{enumerate}
\item a \textbf{four-rung method ladder} ($\sys$ $\rightarrow$
$\gtohero$ $\rightarrow$ $\bayeshero$ $\rightarrow$ deception) isolating
each source of advantage against a five-opponent panel;
\item a \textbf{paired evaluation protocol} (shared deals, all-in equity
correction, moving-block bootstrap CIs) separating modeling skill from
card luck;
\item a \textbf{three-level calibration analysis} (hand posteriors
calibrated, style posteriors aggression-biased, meta-cognition
uninformative) plus a pre-registered gate ablation locating the value of
gating in \emph{when}, not \emph{how much}, to exploit;
\item a \textbf{boundary result with mechanism}: single-opponent reads
win heads-up but collapse in multiway pots;
\item a \textbf{counter-play result with mechanism}: an opponent's model
of the agent is cheaply writable---passively at zero cost, and actively
via image seeding, which the deceived exploiter absorbs by rewriting its
narrative model rather than re-closing its gate.
\end{enumerate}

Across a thousand paired hands, the strongest rung, solver prior plus
memory, earns about $780$ \bbh{} over the memory-only baseline. At a six-max
table, roughly sixty percent of the memory agent's profit traces to the
single most exploitable opponent: profit comes from opponents' leaks. For LLM
agent design, the upshot is that opponent modeling is real but
bounded: effective heads-up, fragile in multiway pots and against adaptive
opponents.

\section{Related Work}
\textbf{Solver-based poker.} Superhuman poker was achieved by combining
counterfactual-regret minimization \citep{brown2019deepcfr} with deep value
networks (DeepStack \citep{moravcik2017deepstack}, Libratus
\citep{brown2018superhuman}) and search with self-play regret networks \citep{brown2020rebil,zhang2026fpdou}. These systems target \emph{equilibrium} play;
exploiting a specific non-equilibrium opponent is deliberately out of scope,
precisely the gap our ladder studies. Our B3/B4 agents use an approximate
solver as a \emph{prior to deviate from}, not as the final policy.

\textbf{Classical opponent modeling.} Exploiting a specific opponent predates
deep learning: Loki modeled opponents from observed statistics
\citep{billings1998opponent}, Bayes' Bluff maintained Bayesian opponent
models \citep{southey2005bayesbluff}, and game-theoretic opponent modeling
was scaled to large imperfect-information games
\citep{ganzfried2011opponent}. The lasting caution is Johanson and Bowling's:
a best response to an \emph{estimated} model is itself exploitable, so
data-biased counter-strategies interpolate toward equilibrium, paying for
model error \citep{johanson2009databiased}. Our confidence gate asks the
same question---when not to exploit---but answers it from the LLM's
calibrated reads rather than precomputed abstractions, opening exploitation
with evidence maturity and, per the ablation, earning its keep through
\emph{timing} rather than level (\S\ref{sec:beta}).

\textbf{LLM agents in poker.} LLMs have been tried across strategic games
\citep{bakhtin2022cicero,hu2024gamesurvey,cui2026generalizable,pei2026great}, and recent benchmarks probe LLM
poker ability
\citep{gupta2023poker,huang2024pokergpt,zhang2024agentpro,zhuang2025pokerbench}:
\citet{lin2026howfar} find frontier LLMs remain far from professional play
even with agentic tool use; \citet{singla2026pokerarena} introduce a
tournament platform with a three-layer memory architecture, showing
aggregate winnings poorly predict per-axis reasoning skill. Both evaluate
\emph{play quality of the LLM itself}. We instead treat \emph{per-opponent
adaptation} as the dependent variable and dissect \emph{which}
opponent-modeling signals (statistics, narrative memory, style and hand
posteriors, meta-cognition) carry calibrated information.

\textbf{LLM memory architectures.} Hierarchical and iterative memory for
LLM agents is an active design space \citep{park2023generative,
shinn2023reflexion, packer2023memgpt, lewis2020rag, wang2024agentsurvey,yang2025coarse,cui2025self,wang2026hymem,zhang2026convmem},
motivated also by the fragility of raw long-context use
\citep{liu2024lostmiddle}. Our contribution is not a new memory
architecture but a \emph{measurement} of what such memory buys in an
adversarial, partially observable domain, including its failure modes and
the cost of being modeled in return.

\textbf{Calibration of LLM probabilities.} LLMs report better-than-chance
but imperfect uncertainty
\citep{kadavath2022know,tian2023calibration,xiong2024confidence}. We extend
calibration analysis from single-probability elicitation to a three-level
poker reading stack and show a clean separation---hand-strength posteriors
calibrate well, style posteriors are aggression-biased, meta-cognition is
nearly uninformative---with direct architectural consequences (gate on what
calibrates).

\textbf{Theory of mind: contested, and fragile where it matters.} Kosinski
reports that frontier LLMs pass standard false-belief batteries at human
level \citep{kosinski2024tom}; Ullman shows that trivial perturbations of
the same tasks collapse performance \citep{ullman2023tom}; earlier analyses
attribute the apparent success to associative shortcuts
\citep{sap2022neural}. Our three-level decomposition offers a within-domain
resolution: inferring hidden state from public evidence (the hand posterior)
calibrates well, while the intentional-stance prediction---what the opponent
will \emph{do} next---is worse than uniform (\S\ref{sec:calibration}).

\textbf{Multi-agent deception and its defense.} LLM agents deceive
strategically: under performance pressure they fake compliance
\citep{scheurer2023deceive}, and hidden-role and negotiation settings reward
it \citep{xu2023werewolf,bakhtin2022cicero}; Park et al.\ survey examples
and defenses \citep{park2024aideception}. What is barely studied is the
\emph{defended} side: corrupting a modeling agent's opponent-model rather
than its inputs. Our camouflage and image-seeding rungs instantiate exactly
this attack (\S\ref{sec:camo}): the villain's narrative memory is rewritten
at near-zero cost while its confidence gate stays blind, locating the
vulnerability in the memory layer rather than the decision rule.

\section{Method}
\subsection{Settings}
\textbf{Game.} We play no-limit Texas Hold'em. Each player receives two
private hole cards; five community cards are revealed across four betting
streets (preflop, flop with three cards, turn, river). On each street a player
may fold, call the current bet, raise by any amount up to its stack, or go
all-in. A hand ends when all but one player fold (the last player takes the
pot, unshown cards stay hidden) or after river betting, where the best
five-card hand assembled from a player's two hole cards and the five
community cards wins the showdown (ties split the pot). Two forced bets, the
small blind and the big blind (bb), seed the pot each hand. Profits are
reported in big blinds per hundred hands (\bbh{}).

\textbf{Matches.} Heads-up (one hero vs.\ one opponent; six-max in
\S\ref{sec:sixmax}), 2000-chip stacks, blinds 5/10 (bb\,=\,10 chips),
integer chips, 200 hands per matchup with stacks reset each hand. All LLM
calls use the same commercial model (\texttt{glm-5.2}) for both the hero and
LLM opponents, so any advantage attributed to memory or reading is an
advantage of \emph{architecture}, not of base-model strength.

\subsection{Hierarchical opponent memory}
\label{sec:memory}

The raw material of opponent modeling is the public history: every action,
board, and showdown. Two hundred hands of it exceed what an LLM can usefully
attend to at decision time, and even if it fit, the exploitable
regularities (``folds to turn raises,'' ``overplays top pair'') are buried
under card noise that will never repeat. What the agent needs is not the
history but a \emph{model distilled from it} \citep{jin2022build}, kept at the three time scales
a professional keeps: what just happened, who this player is, and what the
numbers say (Figure~\ref{fig:memory}).

Two degenerate designs bracket the space. Feeding the full history into the
prompt is unbounded: cost grows with match length, attention dilutes, and
stale detail from hand 3 carries the same weight as fresh evidence. Keeping
only running statistics is bounded but mute: a VPIP/PFR pair says that an
opponent is loose-aggressive, not \emph{how} to attack them: which lines
they fold to, how they size bluffs versus value. Our memory navigates
between the two, one level per time scale:

\begin{figure*}[t]
\centering
\begin{minipage}[t]{0.44\textwidth}
\centering
\includegraphics[width=\textwidth]{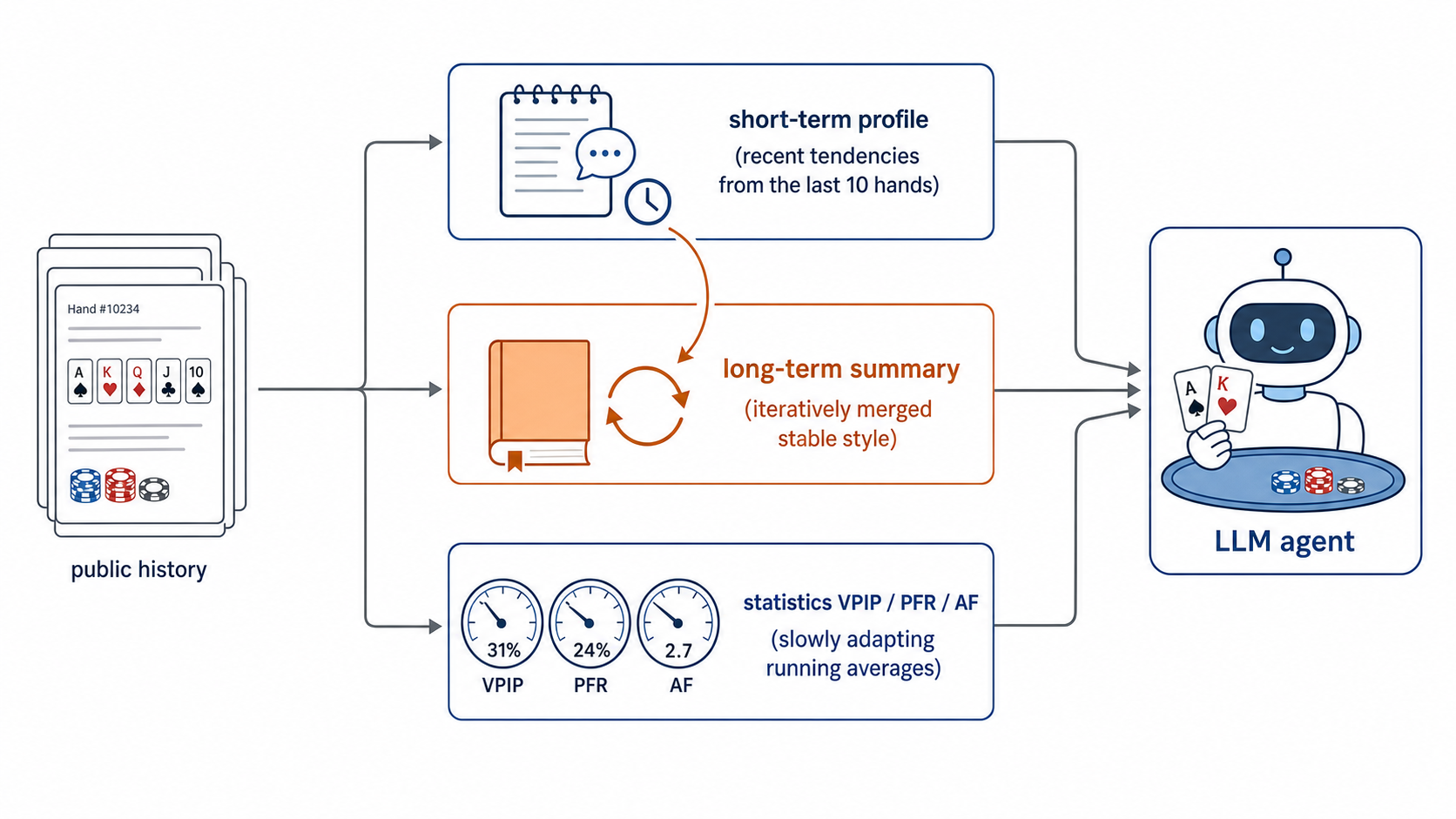}
\caption{Hierarchical opponent memory: public history (hole cards masked)
is distilled into a 10-hand short-term profile, an iteratively merged
long-term summary ($\le$300 characters), and EWMA statistics (half-life
${\approx}34$ hands), consumed as one labeled block per opponent.}
\label{fig:memory}
\Description{Diagram of the three-level opponent memory pipeline: raw public hand history flows into a short-term profile every ten hands, an iteratively merged long-term summary of at most 300 characters, and EWMA statistics, all consumed as one labeled memory block per opponent at decision time.}
\end{minipage}\hfill
\begin{minipage}[t]{0.44\textwidth}
\centering
\includegraphics[width=\textwidth]{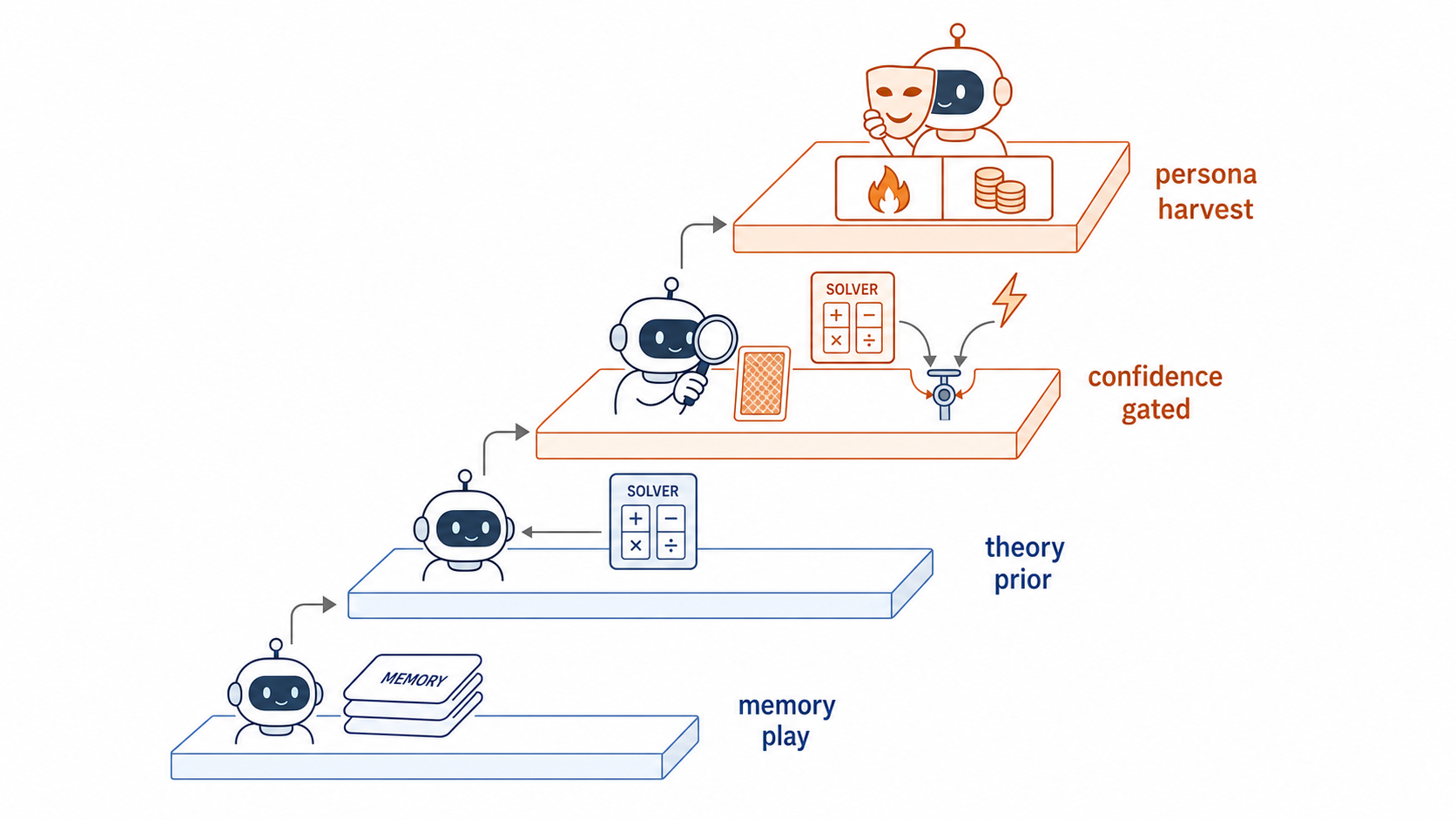}
\caption{The four-rung method ladder: memory; memory plus solver prior;
confidence-gated exploitation ($\beta=CwS$); deception against opponents
that model the agent back.}
\label{fig:ladder}
\Description{Diagram of the four-rung method ladder from pure hierarchical memory, to memory plus a game-theory solver prior, to confidence-gated exploitation with beta equal to C times w times S, to deception against opponents that model the agent back.}
\end{minipage}
\end{figure*}

\begin{enumerate}
\item \textbf{Short-term profile (recent drift).} Every $K{=}10$ hands, a
profiler LLM reads the opponent's last 10 hands (raw logs with
non-winners' hole cards masked) and writes a natural-language profile of
tendencies across situations (preflop aggression, c-betting, response to
raises, river bluffing), closing with concrete exploitable patterns
(``check-raised twice on turn''). This is the only level fast enough to
track tilt and within-session drift.
\item \textbf{Long-term summary (stable identity).} Each new profile is
folded into a persistent summary by iterative merging,
$M_t=\mathrm{merge}(M_{t-1},P_t)$, constrained to at most 300 characters:
key historical traits are kept, new observations integrated, and superseded
ones decay gracefully rather than being overwritten abruptly. The result
is a bounded-cost approximation of unlimited recollection
(``loose-aggressive, cbets 100\%'').
\item \textbf{EWMA statistics (quantitative anchor).} Standard counters
(VPIP, PFR, AF) updated after every hand with
$x \leftarrow 0.98\,x + 0.02\,x_t$ (half-life ${\approx}\,34$
hands). They are cheap, exact, and slowly adapting, and give the two narrative
layers a numeric backbone to be read against.
\end{enumerate}

At decision time the agent reads no raw history at all: each live opponent
enters the prompt as a single labeled memory block: long-term summary
(essential style), short-term profile (current drift), and EWMA statistics.
The labels instruct the model to weigh drift against identity, so
style-drift detection is delegated to the LLM comparing the two narrative
layers rather than to a separate change-point detector (full prompts in
the supplementary material). The pipeline adds only a handful of
summarization calls per ten hands on top of per-decision calls. This
substrate is what every later rung builds on: $\gtohero$ deviates from its
solver prior only when this memory justifies it, $\bayeshero$'s gate
weights reads by profile maturity $w=n/(n+20)$, and the mirror opponent
runs the identical memory, which is precisely what the deception
experiments of \S\ref{sec:camo} turn against it.

\subsection{Method ladder}
Figure~\ref{fig:ladder} summarizes the ladder; each rung adds one source of
advantage over the one below.

\textbf{Rung A ($\sys$)}: the LLM \emph{is} the policy, and memory is its
only opponent-derived input,
\begin{equation}
a_t \sim \pi_{\mathrm{LLM}}\big(\cdot \mid s_t,\ M_t\big),
\end{equation}
where $s_t$ is the decision-time state (cards, pot, stacks, this hand's
action history) and $M_t$ the memory block of \S\ref{sec:memory}.

\textbf{Rung B3 ($\gtohero$)}: a fast approximate solver runs alongside.
Given the hero's cards and board it Monte-Carlo-estimates the hand's equity
against the live opponents' full ranges ($25$k trials), then compares the
EVs of fold/call/raise under fixed sizings; call its suggestion
$a^{\mathrm{sol}}_t=\pi_{\mathrm{GTO}}(s_t)$. At every decision the
suggestion enters the prompt as a single line of text (``solver suggests
$a^{\mathrm{sol}}_t$; adopt it unless opponent memory justifies
deviation''), and the LLM emits the final action freely:
\begin{equation}
a_t \sim \pi_{\mathrm{LLM}}\big(\cdot \mid s_t,\ M_t,\ a^{\mathrm{sol}}_t\big).
\end{equation}
The baseline-to-exploitation mixture is thus arbitrated by the LLM
\emph{in natural language}; there is no code-level blending.
\textbf{Rung B4 ($\bayeshero$)}: rather than delegating the mixture to prose,
the agent asks the LLM for explicit posteriors in a single JSON call:
\begin{itemize}
\item $P(\text{style}\in\{\text{TP},\text{TAG},\text{LP},\text{LAG},\text{BAL},\text{MAN},\text{ADP}\})$ (7-way),
\item $P(\text{current hand strength}\in\{\text{NUTS},\dots,\text{WEAK}\})$ for the key opponent (5-way),
\item per-action relative EVs and the opponent's next-action distribution.
\end{itemize}

The gate and the mixture are computed in code, not by the LLM:
\begin{equation}
\begin{gathered}
\beta_t=\min\!\big(C_t\,w_t\,S_t,\;1-\alpha_{\min}\big),\qquad
\alpha_t=1-\beta_t,\\
a_t\sim\alpha_t\,\pi_{\mathrm{GTO}}+(1-\alpha_t)\,\pi_{\mathrm{exploit}},
\end{gathered}
\end{equation}
where $\pi_{\mathrm{exploit}}$ samples the five canonical actions
(fold / call / half-pot raise / pot raise / all-in) from softmax(EV/$\tau$),
and:
\begin{itemize}
\item $C$ = \textbf{hand-read confidence}: $C=\min\!\big(2.7\,(1-H_{\mathrm{norm}}),\,1\big)$, with $H_{\mathrm{norm}}$ the normalized entropy of the 5-bucket hand posterior (scale $2.7$ set in a 20-hand pilot so a typical confident read maps to $C\approx0.75$);
\item $w$ = \textbf{profile maturity}: $w = n/(n+n_0)$ with $n$ hands observed and $n_0=20$;
\item $S$ = \textbf{expected exploitability}: $S=\sum_\sigma P(\sigma)\,S_\sigma$ against a fixed per-style table (maniac $0.95$, lag $0.90$, loose-passive $0.80$, tight-passive $0.70$, tag $0.50$, adaptive $0.40$, balanced $0.20$).
\end{itemize}
Constants: $\alpha_{\min}=0.1$ (the solver always keeps a $10\%$ floor) and
$\tau=0.3$; on parse failure the agent falls back to the solver action.

\textbf{Rung exp6 ($\camohero$)}: a post-hoc expression rewriter
$\tilde{a}_t=\kappa(a_t)$ that is the identity until the opponent profile
matures ($w \ge 0.6$). Once active, the agent randomizes its raise sizing
uniformly over
$\{0.5, 0.75, 1.0\}\times(\text{pot}+\text{to-call})$ and, holding a
high-confidence nuts read, slow-plays with probability $p_{\mathrm{trap}}=0.3$,
decorrelating its betting from its hand strength so that opponents modeling
the agent see noisier statistics. The layer rewrites only the
\emph{expression} of an action; it touches neither the decision pipeline nor
the information set.
\textbf{Rung exp6b ($\imgcamo$)}: a two-phase \emph{active} deceiver built on
B4, $\tilde{a}_t=g_{\phi_t}(a_t)$ with phase $\phi_t=\mathbf{1}[t<70]$
(the indicator function).
Phase~A ($\phi_t{=}1$) converts pipeline-chosen passive actions into bluff
raises (limp${\to}$iso-raise $p{=}.6$, check${\to}$bet $p{=}.6$,
call${\to}$bluff-raise $p{=}.35$; sizing $0.5$--$0.9\times$
pot${+}$to-call), seeding a loose-aggressive persona in the opponent's
memory; folds are never converted. Phase~B ($\phi_t{=}0$, $t\ge70$) stops all
synthetic bluffing and only \emph{upsizes} raise actions to at least
$1\times$(pot${+}$to-call), harvesting the stale persona. Like the
camouflage layer it never touches the information set. Its evaluation
(\S\ref{sec:exp6b}) pits it against the read-gated exploiter itself as the
villain.

\subsection{Information-set integrity}
All agents decide from public information only: own cards, community cards,
action history, and memories built from public histories. Concealed hole cards
enter \emph{only} offline, for calibration and analysis. An automated audit
test asserts that no decision prompt or history extractor can leak an
opponent's live hole cards.

\section{Evaluation Protocol}
\label{sec:protocol}
\textbf{Paired deals.} All arms of a comparison face each opponent with
\emph{identical deal sequences}: the per-hand deck is a deterministic function
of (master seed, opponent set, hand index), independent of arm identity, so
arm differences are free of card luck at the hand level.
\textbf{All-in EV correction.} For each hand that ends all-in with cards to
come, we replace the realized profit of the contested pot with
equity$\times$contested-pot (preflop: 20k-trial Monte Carlo; flop/turn: exact
enumeration), leaving uncalled chips untouched; adjusted profits remain
zero-sum. This removes the last dominant noise source (showdown luck) without
changing the expected value of either arm.
\textbf{Uncertainty.} 95\% moving-block bootstrap CIs (block 20 hands) on
bb/100, plus paired $t$-tests and Wilcoxon signed-rank tests on per-hand
profit differences; we report both nominal and sensitivity analyses.
\textbf{Opponent panel.} tight-passive (TP), loose-aggressive (LAG), GTO
(fast approximate solver), an API LLM agent, and a \emph{mirror} memory agent
with the same architecture as the hero. Rule-based opponents use no LLM and
are exactly reproducible; GTO opponents are stochastic at the seed level
(noted where relevant).
\textbf{Six-max.} The hero faces five opponents (one per style) with button
rotation; per-opponent profit attribution distributes each hand's profit
pro-rata among the hand's losers/winners.

\section{Results}
\subsection{Memory alone exploits the exploitable}
\label{sec:rungA}
Table~\ref{tab:exp2} shows the pure-memory agent ($\sys$) across the panel
(200 hands each). Profits concentrate on the exploitable styles: against
loose-aggressive play the agent earns $+849$ actual / $+805$ EV-corrected
\bbh{} with the only EV-corrected CI entirely above zero. Against the
fast-tier GTO opponent the realized $+1317$ \bbh{} loses significance under
EV correction, and we do not claim the agent beats approximate-GTO play.
Against the same model \emph{without} memory (api\_llm) the paired gap
($+21$ actual, $-132$ EV-corrected) is not separable at $n{=}200$ (win rate
64.5\% but ``win small, lose big''), and the mirror match against an agent
with the \emph{same} memory architecture lands at $\approx 0$ ($-7.8$
\bbh{}, zero all-ins), which doubles as a symmetry sanity check of the
measurement pipeline. Two degenerate styles (all-in maniac, periodic drift)
are analyzed in the supplementary material.

\begin{table*}[t]
\centering\footnotesize
\caption{Rung A (pure hierarchical memory), heads-up, 200 hands per cell.
95\% moving-block bootstrap CIs.}
\label{tab:exp2}
\begin{tabular}{lrrl}
\toprule
Opponent & \bbh{} actual [CI] & \bbh{} EV-corr.\ [CI] & Win\,\% \\
\midrule
tight & $+62.8$ [$-0.8, 126.8$] & $+62.8$ [$-2.3, 127.5$] & 91.5 \\
lag & $+849.3$ [$111.7, 1932.0$] & $+804.8$ [$60.6, 1877.6$] & 54.5 \\
gto (fast) & $+1316.5$ [$3.7, 2510.1$] & $+1048.2$ [$-130.4, 2157.4$] & 65.0 \\
api\_llm & $+20.8$ [$-212.2, 524.1$] & $-132.2$ [$-243.1, 85.3$] & 64.5 \\
memory (mirror) & $-7.8$ [$-114.3, 108.3$] & $-7.8$ [$-103.8, 108.8$] & 55.5 \\
\bottomrule
\end{tabular}
\end{table*}

\subsection{Memory ablation: profit from memory, not prompt scaffolding}
\label{sec:exp7}
A priori, Rung~A's profit could come from the memory \emph{content} or
merely from a longer, well-structured prompt. We disentangle the two with a
read-layer ablation: an agent identical to $\sys$ (same GLM model, same
decision-prompt skeleton, instruction text, and block structure, byte for
byte) whose long-term summary, short-term profile, and EWMA statistics are
replaced by a neutral ``no data'' placeholder. The memory \emph{pipeline}
still runs on both arms (the mirror opponent keeps profiling the agent), so
the environment is unchanged; only what the agent reads differs. Paired
same-seed against Rung~A over the full panel
(Table~\ref{tab:exp7}), the memory increment dissociates by opponent
stationarity. Against the three stationary rule-based opponents it is
positive everywhere ($+40$, $+482$, $+686$ \bbh{}): memory carries 63\% of
Rung~A's profit against tight, 57\% against lag, and 52\% against gto,
while the no-memory agent is itself profitable ($+23$/$+368$/$+630$): roughly half
of the baseline profit is model-plus-scaffolding, the other half is memory
content. Against the two adaptive LLM opponents the increment is negative
($-84$, $-105$ \bbh{}; not separable in the mean, significant at the median
by Wilcoxon $p{=}.04$/$.002$): narrative profiles of opponents that
\emph{change} go stale and mildly mislead, consistent with the stateless-LLM
result above. Pooled, A$-$nomem is $+204$ \bbh{} actual ($+195$
EV-corrected); the mean-level CI ($[-76,501]$, $t\ p{=}.11$) does not
exclude zero because the increment is heavy-tailed---it concentrates in
the large pots where a profile that says ``he cannot fold'' converts into
a bigger bet---while the rank test shows a robust overall shift (Wilcoxon
$p{=}3.1\times10^{-9}$). We state the claim at the level the data support:
memory content, not prompt scaffolding, carries about half of Rung~A's
profit against stationary opponents, and adds nothing against adaptive
ones. Layer-level ablations are deferred to the extended version.

\begin{table*}[t]
\centering\footnotesize
\caption{Read-layer memory ablation ($n{=}200$ per cell, paired same-seed).
A$-$nomem is the memory increment; 95\% moving-block bootstrap CIs.}
\label{tab:exp7}
\begin{tabular}{lrrll}
\toprule
Opponent & A & A-nomem & $A-$nomem [CI] & $p$ (t / Wilcoxon) \\
\midrule
tight & $+63$ & $+23$ & $+40$ [$-6, 89$] & .17 / $5.6{\cdot}10^{-5}$ \\
lag & $+849$ & $+368$ & $+482$ [$-338, 1404$] & .25 / .91 \\
gto (fast) & $+1316$ & $+630$ & $+686$ [$-224, 1694$] & .094 / $4.1{\cdot}10^{-6}$ \\
api\_llm & $+21$ & $+105$ & $-84$ [$-403, 304$] & .66 / .040 \\
memory (mirror) & $-8$ & $+97$ & $-105$ [$-304, 93$] & .51 / $2.2{\cdot}10^{-3}$ \\
\midrule
pooled & & & $+204$ [$-76, 501$] & .11 / $3.1{\cdot}10^{-9}$ \\
\bottomrule
\end{tabular}
\end{table*}

\subsection{Solver prior + memory: broad lift}
\label{sec:rungB3}
Injecting the solver prior ($\gtohero$) with memory on top improves every
one of the five matchups (paired, same deals; Table~\ref{tab:exp3}). The
pooled paired difference is $+779.7$ \bbh{} [273, 1406]
($t$-test $p{=}4.7\times10^{-5}$; Wilcoxon $p{=}1.4\times10^{-2}$; sign test
5/5, $p{=}0.031$), EV-corrected $+863.8$. The largest single effect is
against the fast-tier GTO opponent ($+2835.8$ [854, 5313]), consistent with
the prior patching the memory agent's biggest strategic weakness rather than
its opponent-reading. Note exp3 predates the exp4 hero and involves prompt
differences, so we read it as a system-level comparison, not a single-variable
ablation; the single-variable ablation of the memory itself is
\S\ref{sec:exp7}.

\begin{table*}[t]
\centering\footnotesize
\caption{Rung B3 (GTO prior + memory) vs.\ Rung A, per-opponent paired
differences (\bbh{}, 95\% CI).}
\label{tab:exp3}
\begin{tabular}{lrr}
\toprule
Opponent & B3 & B3$-$A [CI] \\
\midrule
tight & $+88.1$ [$52, 120$] & $+25.4$ [$-27, 69$] \\
lag & $+1267.0$ [$87, 2604$] & $+417.7$ [$-632, 1498$] \\
gto (fast) & $+4152.2$ [$2826, 5672$] & $\mathbf{+2835.8}$ [$854, 5313$] \\
api\_llm & $+115.3$ [$-122, 420$] & $+94.4$ [$-319, 377$] \\
memory (mirror) & $+517.6$ [$-141, 1568$] & $+525.4$ [$-114, 1491$] \\
\midrule
\multicolumn{2}{l}{Pooled (1000 pairs)} & $\mathbf{+779.7}$ [$273, 1406$] \\
\bottomrule
\end{tabular}
\end{table*}

\subsection{Read-gated exploitation: wins where reading works}
\label{sec:rungB4}
The full read-gated agent ($\bayeshero$) produces the sharpest split in the
study (Table~\ref{tab:exp4}). It attains the best single-matchup result of
any arm against lag ($+1472$ \bbh{}), but regresses sharply against the
balanced opponent ($-443$ \bbh{}; B4$-$A $-1760$ [$-3428, -610$],
$p{=}2.9\times10^{-3}$). Pooled, B4 is indistinguishable from A
($-206.3$ [$-657, 227$]) and significantly below B3 ($-986.0$
[$-1778, -407$], $p{=}6.0\times10^{-7}$): handing the LLM explicit reading
responsibility \emph{redistributes} profit toward opponents whose reads are
reliable rather than raising the mean. The mirror match stays positive
($+426$) while the memoryless LLM exploits B4 in turn ($-293$), previewing
the camouflage question of \S\ref{sec:camo}.

\begin{table*}[t]
\centering\footnotesize
\caption{Three-arm comparison (A memory / B3 solver+memory / B4 read-gated),
\bbh{} with 95\% CIs; paired differences B4$-$A and B4$-$B3.}
\label{tab:exp4}
\begin{tabular}{lrrrr}
\toprule
Opponent & A & B3 & B4 & B4$-$B3 [CI] \\
\midrule
tight & $+63$ & $+88$ & $+49$ & $-39$ [$-121, 55$] \\
lag & $+849$ & $+1267$ & $\mathbf{+1472}$ & $+205$ [$-991, 1325$] \\
gto (fast) & $+1316$ & $+4152$ & $-443$ & $\mathbf{-4596}$ [$-6689, -3479$] \\
api\_llm & $+21$ & $+115$ & $-293$ & $-408$ [$-965, 206$] \\
memory (mirror) & $-8$ & $+518$ & $+426$ & $-92$ [$-889, 461$] \\
\midrule
\multicolumn{4}{l}{Pooled B4$-$A} & $-206.3$ [$-657, 227$] \\
\multicolumn{4}{l}{Pooled B4$-$B3} & $\mathbf{-986.0}$ [$-1778, -407$] \\
\bottomrule
\end{tabular}
\end{table*}

\subsection{What the LLM reads right and wrong}
\label{sec:calibration}\label{sec:beta}
We evaluate the three reading signals of $\bayeshero$ against ground truth
available offline (never shown to the agent), then probe with a gate
ablation what the miscalibration costs.

\textbf{Level 2, current-hand strength (calibrated).} On hands that reached
showdown ($n{=}2132$ decisions with a realized ranking), the posterior
$P(\text{NUTS}\cup\text{STRONG})$ tracks reality closely across the range
(Figure~\ref{fig:calibration}; binned counts in Table~1 of the
supplementary material); Brier score $0.152$
vs.\ $0.173$ for the base-rate predictor.

\begin{figure}[t]
\centering
\includegraphics[width=0.88\columnwidth]{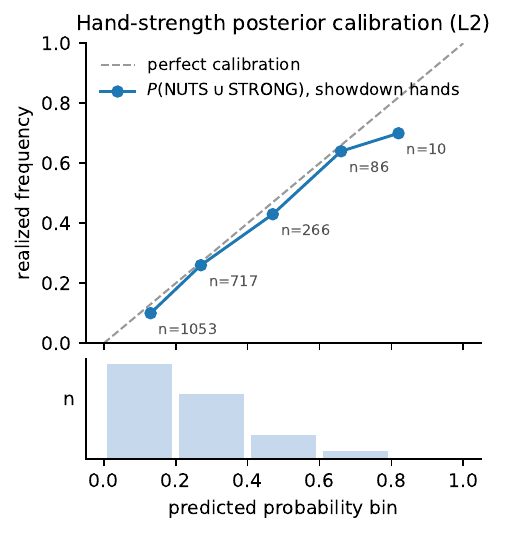}
\caption{Level-2 reliability: predicted $P(\text{NUTS}\cup\text{STRONG})$
vs.\ realized frequency at showdown ($n{=}2132$ decisions; bin counts shown
below). Points sit on the diagonal across the usable range.}
\label{fig:calibration}
\Description{Reliability diagram: predicted probability of a strong shown-down hand versus realized frequency across five bins, with points close to the diagonal; a bar histogram below shows bin counts decreasing from 1053 in the lowest bin to 10 in the highest.}
\end{figure}

\textbf{Level 1, style (biased toward aggression).} Argmax style accuracy is
$22.4\%$ (612/2735), average posterior mass on the true type $0.219$ vs.\
$1/7{=}0.143$ uniform---above chance but weak. The failure mode is
directional: the near-balanced GTO opponent is read as LAG in 80\% of
decisions, which inflates its expected exploitability $S$ to $\approx0.84$
(balanced prior: $0.2$; right panel of Figure~2 in the supplementary
material) and authorizes
exploitation of an opponent that should not be exploited, the direct root of
the gto regression.

\textbf{Level 3, opponent next-action (worse than uniform).} Predicted
fold/call/raise distributions score log-loss $1.171$ vs.\ $1.099$ for the
uniform baseline ($n{=}2306$): this ``theory-of-mind'' signal is
overconfident and uninformative.

\textbf{Gate ablation: timing beats level.}
A natural reading of the calibration results above is that the
miscalibrated $S$ keeps the gate open against balanced opponents, causing
the gto regression.
A pre-registered ablation with \emph{fixed} $\beta\in\{0.3, 0.7\}$
bypassing all three factors falsifies the profit-level version of this
story (Table~2 of the supplementary material). First, the three arms apply
nearly identical
average GTO weight (mean applied $\alpha$: dynamic $0.73$--$0.75$, fixed-0.3
$0.70$, and the reconstructed dynamic $\beta$ is $\approx 0.25$--$0.27$ and
nearly constant across matches), so the dynamic gate does not regulate the
\emph{level} of exploitation, only its \emph{timing}. That timing is worth
money: against lag, the dynamic gate beats fixed $\beta{=}0.3$ by $+854$
\bbh{} ([122, 1807] for dyn$-$b03; equivalently b03$-$dyn $=-854$,
$p{=}0.033$), the only strongly significant
pairwise signal in the ablation. Second, fixed $\beta{=}0.7$ (gate wide
open) does \emph{not} crater against gto ($+323$, best of the three arms),
so openness is not what gto punishes. The B4-family gto regression persists
at every openness level and must lie in the read-exploit pipeline's fit
against balanced opponents. Pooled over all matches, dynamic gating is
indistinguishable from either fixed arm (all $|d| < 120$ \bbh{}, ns).

\subsection{Six-max: where single-opponent reading collapses}
\label{sec:sixmax}
On a six-max table with one opponent of each style (200 hands, stacks reset),
the memory agent alone earns $+1618$ \bbh{} [232, 3107] (EV-corrected
$+1468.7$ [161, 2951]), and per-opponent attribution shows the profit is
harvested in descending order of exploitability: lag $+990$ (61\% of
profit), memory-mirror $+455$, gto $+312$, with small leaks to tight
($-62$) and the memoryless LLM ($-77$).

\begin{figure}[t]
\centering
\includegraphics[width=0.95\columnwidth]{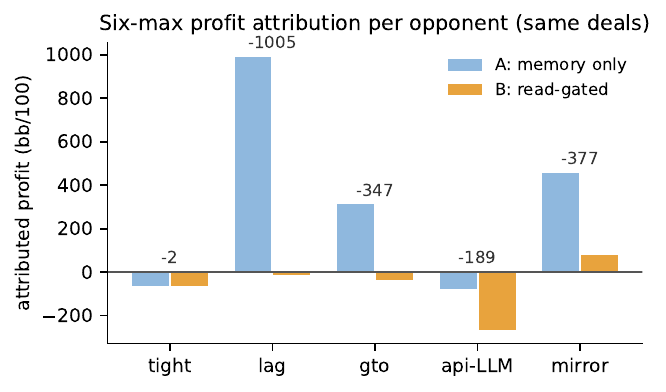}
\caption{Six-max per-opponent profit attribution, memory-only (A) vs.\
read-gated (B), identical deals. Deltas annotate each pair. The lag profit
source, the single biggest heads-up edge, collapses by $-1005$ \bbh{}.}
\label{fig:sixmax}
\Description{Grouped bar chart of six-max profit attribution per opponent for the memory-only agent and the read-gated agent: the large positive lag profit of about 990 collapses to minus 15, and gto and mirror profits shrink, while losses to the memoryless LLM widen.}
\end{figure}

Swapping in the read-gated agent under identical deals turns the table
significantly negative: B$-$A $= -1921$ \bbh{} [$-3364, -655$]
($p{=}0.022$; EV-corrected $-1804$, $p{=}0.023$). Attribution localizes the
collapse (Figure~\ref{fig:sixmax}): the lag profit source is annihilated
($+990 \to -15$), gto drops ($+312 \to -35$), and even the mirror edge
shrinks ($+455 \to +78$), while the loss to the memoryless LLM widens
($-77 \to -266$). Every position deteriorates except UTG; the BTN edge
inverts from $+3633$ to $-1190$. The mechanism is structural: the
key-opponent hand posterior is a
\emph{single-opponent} object, but six-max pots are routinely contested
three-plus ways, and exploitative actions sized against one read are
punished by the remaining players. Multiway-safe gating (shrinking $\beta$
with the number of live opponents) is a direct, testable fix we leave to
future work.

\subsection{The opponent's model is writable}
\label{sec:camo}\label{sec:exp6b}
Two experiments probe the reverse channel: an opponent that models the
agent can itself be modeled---and mislead. A passive camouflage layer
corrupts the opponent's profile at no measurable cost, and an active
image-seeding agent deliberately rewrites the profile of a strong
exploiter.

\textbf{Camouflage: corrupting the opponent's model, at no measurable
cost.} The camouflage layer pays off only against opponents that model the
agent back. Of our panel, only the memory mirror genuinely does (it
profiles the hero every $K$ hands and reads those profiles at decision
time). The memoryless LLM opponent's prompt contains no action history or
memory (supplementary material), and rule/solver opponents are static. We
therefore read exp6 as a cost--benefit account: the memory match is the
sole \emph{benefit} field, the other four are \emph{cost} fields where
deception can only sacrifice expected value. The camouflage arm reruns the
B4 agent with the layer active under the same paired deals.

\textbf{Cost: statistically zero.} Across the four cost fields the paired
difference camo$-$B4 is $-19$ [-59, 7] against tight, $-100$ [-856, 476]
against lag, $+431$ [-162, 1557] against gto, and $+26$ [-676, 572]
against the memoryless LLM (Table~3 of the supplementary material). Pooled
over all five matches, $+85.6$ \bbh{} [-223, 384] ($p{=}0.61$;
EV-corrected $+9.3$). The layer activated on 75--85\% of decisions after
hand ${\sim}35$, rewrote a raise size in 35--108 decisions per match, and
left parseability intact (100\% across 1000 hands). Randomizing the
expression of an action cost nothing measurable, even against the balanced
opponent whose regression motivated sizing discipline in the first place.

\textbf{Benefit: directionally positive, underpowered.} In the sole field
where the opponent actually models the hero, camouflage is worth $+89$
\bbh{} [-618, 848]. The point estimate is positive but 200 hands cannot
distinguish it from zero; we present it as directional evidence, not a
claim.

\textbf{Mechanism: the mirror's model of the hero is corrupted.} The
mechanism analysis is the substantive result (Figure~3 of the
supplementary material). The
mirror's EWMA statistics of the hero end at PFR $0.165$ under camouflage
vs.\ $0.271$ against plain B4 ($-39\%$), with AF $1.71$ vs.\ $1.51$. More
telling is the narrative layer: against plain B4 the mirror's long-term
profile of the hero is a $\sim$1900-character structured document that
maps bet size to hand strength (``value bets are almost always
pot-sized'', ``raises habitually $3.5$--$7\times$'', ``three streets of
pot-sized bets $=$ nuts warning'') and closes with seven concrete
exploits. Against camouflage the same profile collapses to $\sim$330
characters in which sizing is read as a \emph{fixed, meaningless}
``3.5--4.5$\times$'' habit with ``no follow-up plan''. The hero's actual
sizing mix flattens accordingly (raises $\ge 2\times$ pot: $21\% \to 7\%$;
raises in $[0.75,1]\times$ pot: $1\% \to 12\%$). Two honest caveats: the
slow-play trap branch never fired in 1000 hands (its trigger conditions
rarely coincide; sizing noise is the sole operative mechanism), and the
raw correlation between the hero's sizing and showdown outcome was already
near zero against B4 ($r{=}-0.01 \to -0.12$)---the corruption operates on
the \emph{narrative and statistical} layers the mirror consumes, not on a
measurable size--strength correlation.

\textbf{Active image seeding: rewriting the opponent's model of the agent.}
The camouflage layer above randomizes the \emph{expression} of an already
chosen action. A stronger form of deception is to \emph{seed a false
persona}: bluff conspicuously for a phase, let the opponent's profile
consolidate a wrong model, then switch to value-heavy play and harvest the
stale model. We instantiate this two-phase design against the strongest
available adversary: the read-gated exploiter itself (Rung~B4) plays the
villain. The hero (an extension of B4) converts passive actions into
bluff raises during the seeding phase (hands $<70$; limp${\to}$iso-raise
with $p{=}.6$, check${\to}$bet with $p{=}.6$, call${\to}$bluff-raise with
$p{=}.35$; sizing $0.5$--$0.9\times$ pot), then stops bluffing entirely
from hand 70 on, only \emph{upsizing} value raises to at least
$1\times$~pot. The control arm runs plain B4 against the same villain on
identical deals; the villain's per-decision posteriors, gate, and profiles
are logged on both arms.

\textbf{The image takes.} At the end of the seeding phase the villain's
long-term profile of the hero reads, in the image arm, as a
``loose-aggressive shell with terrible pressure tolerance: a
maniac-coward hybrid'' whose river bluffs are frequent and pot-preferring;
the control arm's contemporaneous profile reads ``opportunistic bluffer
and passive showdown player'' with near-zero river aggression. The
villain's posterior mass on loose types for the hero runs persistently
higher in the image arm (windows 0--79: $0.59{\to}0.84$ vs.\
$0.45{\to}0.76$), and its EWMA aggression factor for the hero ends at
half the control value (AF $2.62$ vs.\ $4.85$). Seeding a persona
measurably rewrites the opponent's model at both the narrative and the
statistical layer.

\textbf{The arc: real cost, directional recovery.} Seeding is expensive:
over the first 70 hands the paired difference
image$-$control is $-1365$ \bbh{} [$-3306, -302$] (bootstrap CI entirely
negative). After the switch the sign reverses ($+554$ \bbh{} [240, 2303]
over hands 70--104 and $+341$ [$-812, 953$] thereafter), but 200 hands
cannot establish that the harvest repays the seeding (pooled $-219$
[-1378, 683], $p{=}.64$; EV-corrected $-87$). Notably, the villain never
reverts through its gate ($\alpha$ stays within $0.05$ of the control
arm throughout). Its adaptation happens in the \emph{narrative} layer,
where the final profile is forced to log drift and invalidate its own
earlier reads (``river bluffs reappear .\ .\ . the `no river bluffs'
conclusion is void''), while the control arm's final profile remains a
stable four-part exploitation manual. The gate is blind to this attack by
construction: $\beta = CwS$ is a function of read confidence, profile
maturity, and style-inferred exploitability, never of realized profit, so
no losing streak can close it, and the only layer that observes outcomes
(the narrative memory) is precisely the layer the attack rewrites. Deception against a modeling
opponent is thus a real, measurable intervention on the opponent's model,
but converting a rewritten model into net profit requires a longer
harvest window than our 200-hand budget (the cumulative-profit arc and
per-phase breakdown are Figure~1 and Table~4 of the supplementary
material).

\section{Discussion}
Across the ladder, a consistent picture emerges of what LLM opponent
modeling does and does not deliver.

\textbf{What carries weight.} Layered statistical and narrative memory is
enough to beat strongly stylized opponents (\S\ref{sec:rungA}; the ablation
attributes half of it to memory content, \S\ref{sec:exp7}), and a solver prior
multiplies it (\S\ref{sec:rungB3}). LLM hand-strength posteriors are genuinely
calibrated (\S\ref{sec:calibration})---an LLM asked ``how strong is this
player's shown-down range?'' answers honestly. Where reading is honest,
timing exploitation to confidence pays (\S\ref{sec:beta}).

\textbf{What fails, and instructively.} The failure modes are not random:
style reading is \emph{directionally} biased (everything aggressive reads
LAG), which is exactly the direction that inflates exploitability estimates
and authorizes bad deviations; theory-of-mind next-action prediction is
worse than uniform; and neither failure is fixed by changing how much the
gate opens (\S\ref{sec:beta}). The architecture lesson is to gate on signals
that calibrate (hand posteriors, confidence) and to distrust signals that
do not (style-based exploitability, action prediction), or to re-estimate
exploitability from realized deviation, not from style labels.

\textbf{Boundary: multiplayer.} The same per-opponent reading that wins
heads-up loses $-1921$ \bbh{} on six-max (\S\ref{sec:sixmax}), because a
key-opponent posterior is not a pot-level object. Opponent modeling as
currently formulated is a two-player skill; scaling reads to multiway pots
(average over live opponents, shrink $\beta$ with pot attendance) is the
concrete open problem this negative result motivates.

\textbf{Boundary: legibility.} Exploitation makes the exploiter readable:
profits that come from patterned deviations are, in principle, learnable by
an adaptive opponent. \S\ref{sec:camo} shows the reverse channel is
manipulable at almost no cost: corrupting the modeler's narrative and
statistical image of the agent was free in our runs. \S\ref{sec:exp6b}
tests the stronger, \emph{deliberate} version, sacrificing real EV on
early bluffs to seed a false loose-aggressive persona and then harvesting
when the style switches: the persona demonstrably takes (the exploiting
villain's own profile adopts it), the cost is measurable, the recovery is
directional, and the villain adapts by rewriting its narrative model
rather than by re-closing its gate. Across both experiments the pattern
is consistent: an opponent's \emph{model of the agent} is cheaply
writable. Converting a rewritten model into bankable profit requires
harvest horizons longer than our 200-hand budget, which is the concrete
open problem this line motivates.

\section{Limitations}
Sample sizes are 200 hands per matchup---a compute ceiling, not a
statistical choice: one hand issues about six LLM calls and averages six
minutes of wall-clock time, and the memory pipeline cannot be parallelized,
so a single 200-hand match costs ${\sim}20$ hours of serial model time. The
evaluation protocol is built to offset exactly this budget: paired deals and
all-in equity correction strip card and showdown luck, and moving-block
bootstrap CIs quantify what remains; per-matchup CIs stay wide, e.g.\
$\pm$500--1500 \bbh{} at lag. All LLM calls use one model family
(glm-5.2); base-model-specific behavior cannot be excluded. The GTO
opponent is a fast-tier approximate solver, so ``beats GTO'' claims are
bounded to that tier. Six-max attribution is pro-rata bookkeeping, not a
counterfactual decomposition. The camouflage trigger threshold was set a
priori; its slow-play trap branch never fired in 1000 hands, so only the
sizing-noise mechanism is evaluated; and 200 hands cannot power a
profit-level claim in the single field where camouflage helps, nor
establish that image seeding's harvest repays its cost. Both deception
experiments have single arms (no seed-length or persona sweep), and about
a third of the villain's long-term-memory versions are empty placeholders
after failed merges (further protocol caveats in Appendix~C of the
supplementary material). The memory ablation is a read-layer ablation;
layer-level ablations are deferred to the extended version. Opponent
action stochasticity is not controlled by the paired design, which the EV
correction and CIs absorb only partially.

\section{Conclusion}
We measured, rung by rung, what opponent modeling adds to LLM poker agents
under a luck-controlled protocol. Hierarchical memory converts exploitable
styles into profit (the ablation attributes roughly half of it to memory
content, none against adaptive opponents); solver priors broaden the win;
read-gated exploitation concentrates profit where reading calibrates and
loses where it does not (the locus being pipeline fit and style bias, not
gate openness); six-max exposes the two-player boundary of the skill; and
passive camouflage and active image seeding show that an opponent's model
of the agent is cheaply writable. The paired-deal, EV-corrected protocol
and the three-level calibration decomposition are reusable wherever an
agent's advantage is supposed to come from modeling another agent.

\balance

\bibliographystyle{ACM-Reference-Format}
\bibliography{refs}

\end{document}